\documentclass[letterpaper, 10 pt, conference]{ieeeconf}  

\IEEEoverridecommandlockouts                              

\usepackage{graphicx}
\usepackage{amsmath}
\usepackage{mathtools}
\usepackage{amssymb}
\usepackage{algorithm}
\usepackage{algpseudocode}
\usepackage{booktabs}
\usepackage{tabularx}
\usepackage{array}
\usepackage{multirow}
\usepackage{multicol}
\usepackage{url}

\title{\LARGE \bf
Evaluating Foundation Models and Language Reasoning over Explicit and Implicit Command Understanding for Indoor Navigation\thanks{This work was conducted as part of ROB 490 (Directed Study) at the University of Michigan, Ann Arbor}
}

\author
{
    Wei Liu$^{1}$,
    Jianyang Tang$^{1}$,
    Leia Stirling$^{1,2}$
    \thanks{$^{1}$ Wei Liu is with the Robotics Department, University of Michigan, Ann Arbor, MI, 48109 USA. {\tt\small weiliutb@umich.edu}}
    \thanks{$^{1}$ Jianyang Tang is with the Robotics Department, University of Michigan, Ann Arbor, MI, 48109 USA. {\tt\small tangjoe@umich.edu}}
    \thanks{$^{2}$ Leia Stirling is with the Department of Industrial and Operations Engineering, Robotics Department, University of Michigan, Ann Arbor, MI, 48109 USA. {\tt\small leias@umich.edu}}%
}

\begin{document}

\maketitle
\thispagestyle{empty}
\pagestyle{empty}

\begin{abstract}
Indoor robots typically rely on predefined, region-based navigation, which limits their capability of interpreting natural language commands. This paper presents a two-stage, lightweight pipeline that integrates foundation models including GroundingDINO, Segment Anything Model (SAM), and Contrastive Language-Image Pre-Training (CLIP) with a structured scene graph and LLM-based reasoning with Retrieval-Augmented Generation (RAG) mechanism. The system interprets both object-driven, explicit commands and users' intent-driven, implicit commands. We systematically evaluate four factors: perception backbones, reasoning retrieval depth, command types, and objects' relation attributes. Our experimental results demonstrate that the downstream navigation performance is primarily subject to perception fidelity and scene graph quality rather than retrieval depth. Adding CLIP-embedding did not consistently improve our semantic map quality. Object-wise adjacency relationships led to increased success rates when using explicit commands. Implicit commands achieved higher success rates than explicit ones due to multiple appropriate truth outcomes. As users will have specific goals in mind, these findings suggest that intent-driven navigation systems need to consider methods for achieving goals even with language ambiguity. These observations highlight that robust perception and structured representation serve as critical foundations for natural language-driven indoor navigation. 

\end{abstract}

\section{INTRODUCTION}
A fundamental requirement for home robots is the ability to navigate the indoor environment in response to human commands~\cite{alqobali2023survey}. Robot systems such as Amazon Astro, Sanbot, and DJI ROMO can use a stored map of the home environment to navigate to some predefined locations~\cite{cadena2017past}. However, they typically rely on user-specific commands tied to predefined region segmentation such as ``kitchen'', ``bedroom'', and ``living room''~\cite{mccormac2017semanticfusion, rosinol2020kimera}. As a result, they lack a semantic understanding of the environment and are unable to interpret natural language instructions grounded in objects, prior knowledge, or context~\cite{tellex2011understanding}, which limits their utility for context-aware, everyday interaction when the initial novelty wears off~\cite{henschel2021makes}.

\begin{figure}[!t]
    \centering
    \includegraphics[width=\linewidth]{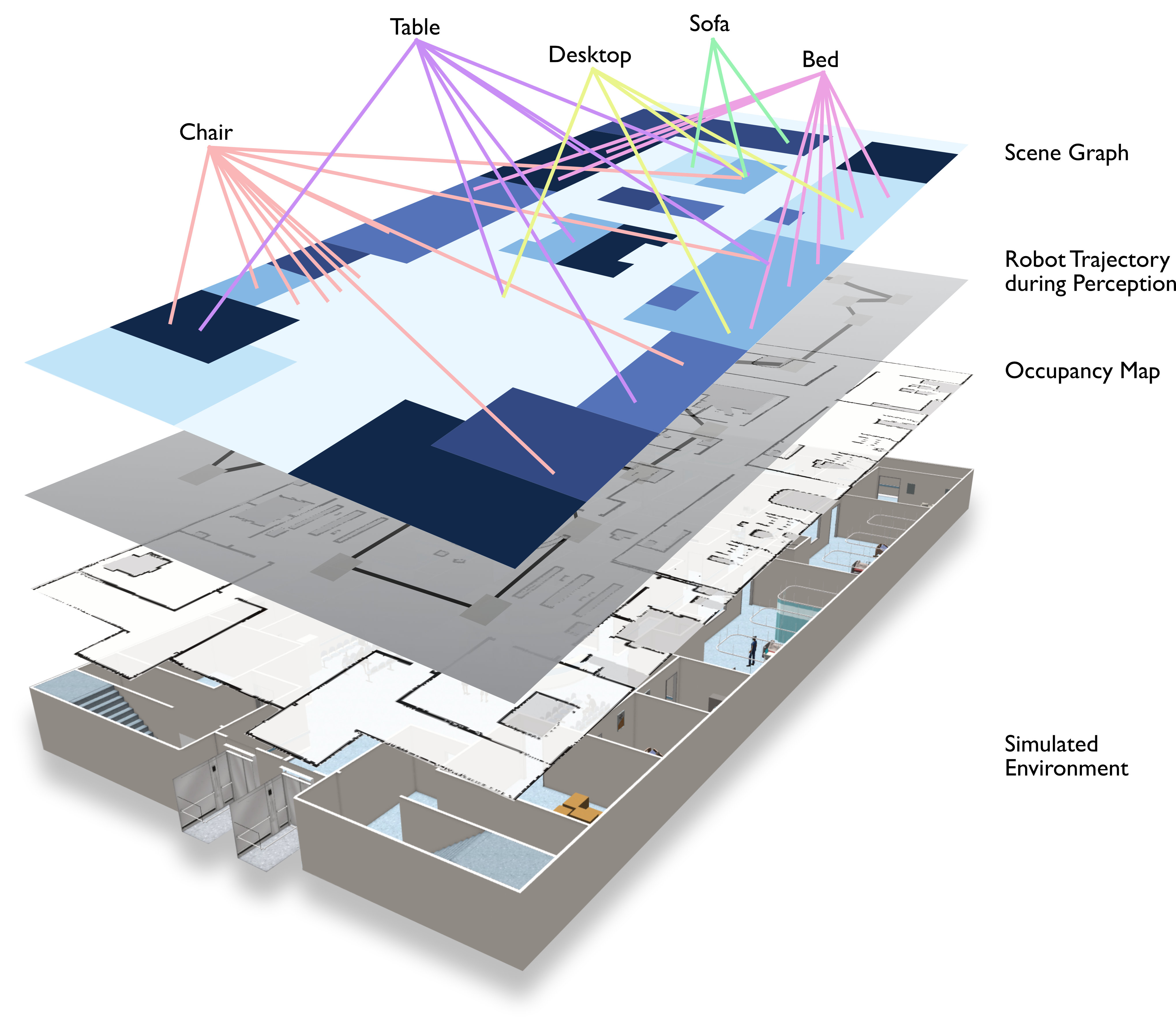}
    \caption{
    The robot builds an occupancy map first, localizes object instances using perception pipeline, and fuses poses and categories into a structured scene graph.
    }
    \label{fig:intro}
\end{figure}

A typical approach to improve semantic understanding is by incorporating an external memory module fed by perception modules~\cite{parisotto2017neural}, which enables robots to accumulate object-centric representation over time~\cite{galindo2005multi, kuipers2000spatial, pronobis2012large, viswanathan2009automated, zhang2024recognize}. Conventional perception modules based on CNN or YOLO series~\cite{redmon2016you, redmon2017yolo9000, redmon2018yolov3} offer real-time semantic detection but generalize poorly to novel or cluttered scenes. These limitations highlight the need for perception systems to produce richer, more generalized semantic representations that reduce reliance on a fixed training dataset. Such semantic representations can then be integrated into a structured semantic map, which is then interfaced with large language model to support higher-level reasoning over objects, spatial relationship, and task-specific context.
 Foundation models, which undergo general-purpose pretraining on vast amount of diverse dataset, are an ideal fit for constructing generalized perception modules due to their excellence in zero-shot scenario and the ability of open-vocabulary object detection~\cite{minderer2022simple, firoozi2025foundation}.
Common foundation models such as Segment Everything Everywhere Model (SEEM)~\cite{zou2023segment}, Contrastive Language-Image Pre-training (CLIP)~\cite{radford2021learning},  Segment Anything (SAM)~\cite{kirillov2023segment}, DINOs~\cite{caron2021emerging, oquab2023dinov2, simeoni2025dinov3}, and GroundingDINO~\cite{liu2024grounding}. address this generalization problem by open-vocabulary and zero-shot detection, providing rich semantic information for the semantic map.

These maps could then serve as the memory module to understand the environment, reasoning about the object-wise relations and executing context-aware navigation~\cite{rosinol20023d}. While models like CLIP and DINO improve open-vocabulary detection, their integration into structured semantic maps still require careful design. The semantic mapping system must ensure consistency by preventing object duplication across frames and maintaining stable identities over time. Additionally, it should be interpretable, meaning that category labels, object attributes, and spatial relations are represented in a format that downstream reasoning modules can use.

Large Language Models (LLMs) have been increasingly integrated with semantic maps for language grounded navigation~\cite{wu2024mind, rana2023sayplan}. ConceptGraph~\cite{gu2024conceptgraphs} constructs 3D scene graphs for open-vocabulary planning and zero-shot navigation but lack systematic evaluation of each individual components. SG-Nav~\cite{yin2024sg} feeds LLMs with an online 3D scene graph to support zero-shot object searching but is unable to process intent-oriented navigation queries. Dai et al.~\cite{dai2024optimal} leverages scene graph representation as a structured search space for task planning. Most methods are typically limited to explicit object-level navigation such as object finding and localization, while humans naturally use both explicit and implicit instructions that rely on context, habits, or spatial relations (e.g., ``I am hungry'' or ``go to a relaxing spot'').

This paper presents a two-stage pipeline combining foundation model perception with LLM-driven reasoning over structured scene graphs. The pipeline allows extraction of objects with semantic attributes detected from the environments based on the occupancy maps constructed, reasoning over both explicit commands with relations added and implicit commands~\ref{fig:intro}. We systematically evaluates four factors that influences navigation performance: 1) the impact of the perception backbone on the quality of the semantic map, 2) how much context the system requires to reach high reasoning accuracy and navigation success rate, 3) the difference between explicit object-goal commands and implicit, and 4) which components have the prominent impact on the overall navigation performance. By enabling the robot to interpret different types of human commands within structured semantic representations, such systems can move closer to achieving intuitive, context-aware, and collaborative interaction in everyday environments.
\section{METHODS}
\begin{figure*}[h!t]
    \centering
    \includegraphics[width=1.0\linewidth]{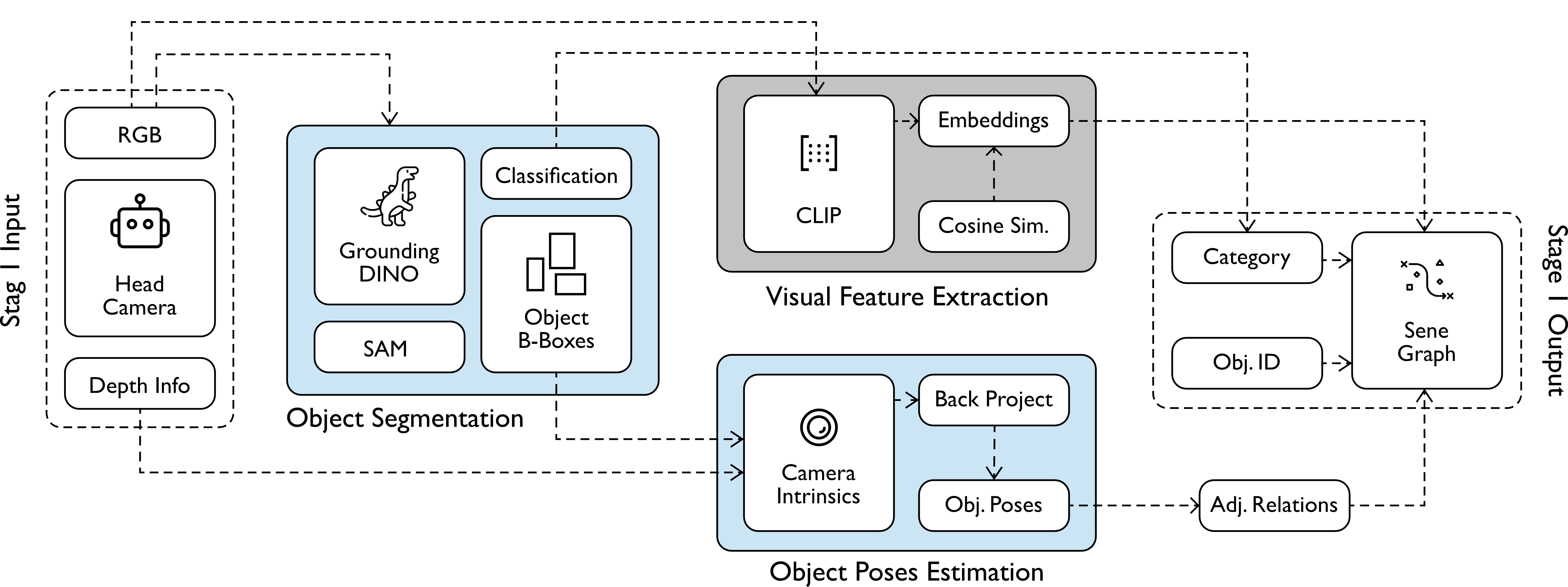}
    \caption{Perception stage: RGB–D observations are processed by GroundingDINO and SAM for object detection and segmentation. CLIP embeddings and back-projected 3D poses are fused into a structured scene graph for reasoning stage.}
    \label{fig:perception-stage}
\end{figure*}

\subsection{Pipeline Overview}
\begin{figure*}
    \centering
    \includegraphics[width=1.0\linewidth]{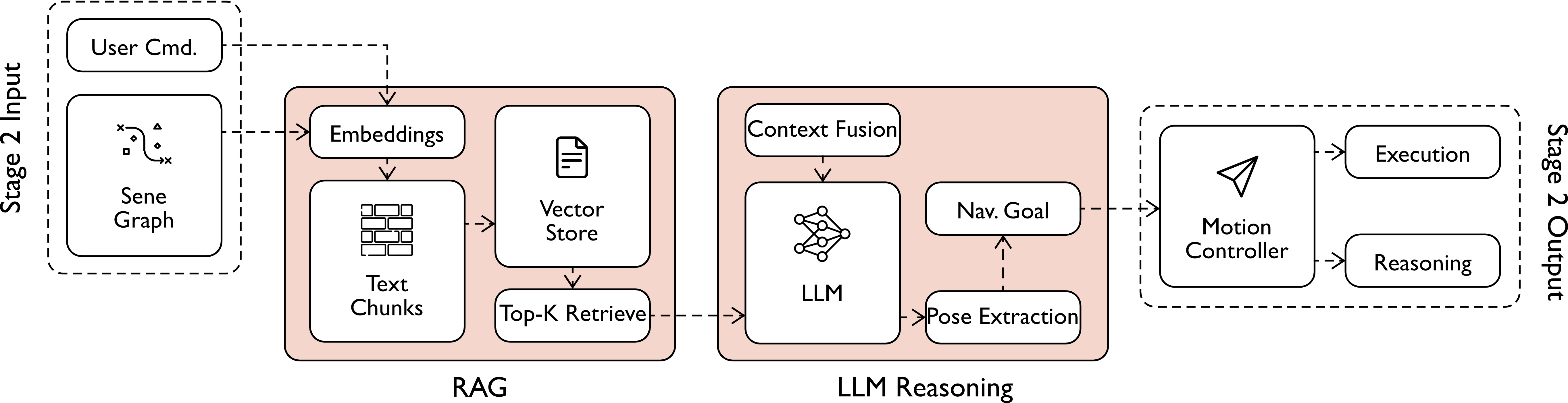}
    \caption{Reasoning and navigation stage: the scene graph is embedded into a vector for top-$k$ retrieval via Retrieval-Augmented Generation (RAG). Retrieved context and the user query fed into LLM to infer a navigation goal, which the motion controller then executes.}
    \label{fig:navigation-stage}
\end{figure*}

Given the RGB-D frames from the robot's head camera and language queries, the system outputs a target pose (position and orientation), and the Robot Operating System (ROS) navigation stack generates the full path. The pipeline consists of two stages:

\begin{enumerate}
    \item \textit{Perception and Semantic Mapping~(Fig. \ref{fig:perception-stage})} We leverage the combination of foundation models including GroundingDINO, SAM, and CLIP as the robot's perception modules to process RGB-D input, detecting  objects with their semantic information. This information is integrated into a scene graph - a structured, node-based scene representation of the navigation environment.
    
    \item \textit{Reasoning and Navigation~(Fig.~\ref{fig:navigation-stage})} The scene graph generated from the previous stage serves as the input for the LLM (\texttt{GPT-4o-mini}) to interpret. Performance of the system in downstream navigation tasks is evaluated using both explicit and implicit human commands within the context of indoor navigation. 
\end{enumerate}

\subsection{Object Detection and Segmentation}
Home environment configurations included objects $\mathcal{C}$ (e.g., ``table'', ``chair'', ``sofa'', etc.) in different locations and poses (Section~\ref{subsec:experiment-setup} includes details on the specific configurations). $\mathcal{C}$ may vary across different environments. This flexibility ensures that the open-vocabulary detectors operate within a contextually meaningful subset of categories instead of relying on a fixed training taxonomy. For each RGB-D frame $I_\text{rgb}$, the GroundingDINO detector returns a set of bounding boxes $\mathbf{B}=\{B_i\}$, confidence score $\mathbf{F} = \{F_i\}$, and corresponding class labels $\mathbf{C}=\{C_i\}$:

\begin{equation}
    f_{\text{GD}}: (I_{\text{rgb}}, \mathcal{C})\rightarrow{\{(B_i, F_i, C_i)\}}
\end{equation}

To achieve pixel-accurate segmentation, we refine these coarse detections using SAM, which produces binary masks $M_i(u,v)\in[0, 1]$ for each $B_i$ where pixels $(u, v)$ belong to the $i^{\text{th}}$ object detected:

\begin{equation}
    f_{\text{SAM}}: (I_\text{rgb}, B_i)\rightarrow M_i
\end{equation}

To reduce false positives, detected objects with $F_i < 0.5$ or bounding boxes exceeding half the image area are filtered out.

\subsection{Embedding-based Classification Refinement}
We added a CLIP embedding as an optional refinement module. For each detected object with bounding box $B_i$, we crop the corresponding image region and extract its CLIP visual embedding using CLIP's \texttt{ViT-B/32} encoder. The embeddings, generated as $t_c$  by CLIP is classified via cosine similarity, which is computed in CLIP's contrastive space:
\begin{equation}
    \text{CosineSim} = \frac{v_i\cdot t_c}{||v_i||\space||t_c||}
\end{equation}
If this classification is different from the initial GroundingDINO's prediction, we update the object category. 

\subsection{Object Pose Back Projection}
To localize objects detected from the environment, we perform pose estimation by projecting the 2D image from the RGB–D camera into the map frame. Let $D(u,v)$ denote the depth at pixel $(u,v)$. With the mask $M(u, v)$ produced by SAM, we first isolate the object’s pixels via element-wise multiplication to only extract the depth value that belongs to each object:

\begin{equation}
    D'(u,v) = D(u,v)\times M(u,v)
\end{equation}
 
We define the set of valid object pixels $\mathcal{P} = \{(u,v)\mid M(u,v)=1,\; D'(u,v) > 0\}$.  For each $(u,v)\in\mathcal{P}$, we back-project to a 3D point in camera coordinates using the pinhole camera model. We obtain the camera intrinsics matrix $\mathbf{K}$ to encapsulate the robot's head camera's internal parameters with focal length ($f_x,f_y$)  and principal points ($p_x, p_y$) , which projects the coordinates from the 3D frame to 2D images. 

\begin{equation}
   \mathbf{K} = \begin{bmatrix}
    f_x & 0 & p_x\\
    0   & f_y & p_y\\
    0   & 0   & 1
    \end{bmatrix} 
\end{equation}

To back project the points, we invert the projection  to obtain the object's coordinate $\mathbf{r}_c$ in camera frame:

\begin{equation}
    \mathbf{r}_c =
    \begin{bmatrix}
        x_c\\
        y_c \\
        z_c
    \end{bmatrix}
    = D'(u, v)\mathbf{K}^{-1}\begin{bmatrix}
    u\\
    v\\
    1
    \end{bmatrix}
\end{equation}

Each point from the camera frame is then transformed into the robot’s base frame by the homogeneous transformation matrix  $\mathbf{T}_{\mathrm{cam}\to\mathrm{base}}$, and further into the map frame via $\mathbf{T}_{\mathrm{base}\to\mathrm{map}}$:
\begin{equation}
    \mathbf{r}_m = \bigl\{\mathbf{T}_{\mathrm{base}\to\mathrm{map}}\;\mathbf{T}_{\mathrm{cam}\to\mathrm{base}}\;\mathbf{r}_c(u,v) \mid (u,v)\in\mathcal{P}\bigr\}
\end{equation}

We take the object’s pose to be the centroid $\mathbf{p}_i$ of these transformed points,
\begin{equation}
    \mathbf{p}_i = \frac{1}{|\mathcal{P}|}\sum_{(u,v)\in\mathcal{P}}{\mathbf{r}_m(u,v)}
\end{equation}

To prevent duplicate estimations, $\mathbf{p}_i$ is inserted into the semantic map only if it is at least a distance $\delta$ (typically 0.5–1.0\,m) away from all previously recorded poses in the same category, i.e. $\|\mathbf{p}_i - \mathbf{p}_j\|_2 \ge \delta$ for all existing $\mathbf{p}_j$. This means that some of the redundant poses are filtered out. 

\subsection{Scene Graph Construction}
Detected instances are represented as graph nodes $v_i\in \mathcal{V}$. Each vertex stores  bounding box $B_i$, class label $C_i$, segmentation  mask $M_i$, and the 3D pose $\mathbf{p}_i$. Valid detected objects would be inserted into $\mathcal{V}$ as $v_i$. The resulting graph thus contains one node per unique object instance. 

To determine the spatial relationship between each node $\mathcal{V}$, edges based on the 3D Euclidean proximity between objects are added. For every pair of nodes $(v_i, v_j)\in\mathcal{V}$, their poses $\mathbf{p}_i$ and $\mathbf{p}_j$ are extracted to calculate the Euclidean distance:

\begin{equation}
    d_{ij} = ||\mathbf{p}_i - \mathbf{p}_j||
\end{equation}

The edges $e_{ij}\in \mathcal{E}$ will be added to the graph if and only if the pair is less than a distance threshold $\tau$.

\begin{equation}
    e_{ij}\in \mathcal{E}\iff d_{ij}\leq \tau 
\end{equation}

The resulting scene graph $\mathcal{G}$ provides a compact and structured semantic map that ties together the detection bounding box, segmentation mask, category label, and object poses. It then serves as the basis for the high-level reasoning modules to reason over. The robot can then interpret natural language queries, locate objects, and plan navigation in the subsequent pipeline stages. 

\subsection{LLM-based Reasoning for Navigation}

Given the graph $\mathcal{G}$ constructed from the perception stage, the objective for the high level navigation stage is to infer a navigation pose $p^* = [x^*, y^*, z^*]^\top$ with the natural language query $\mathcal{Q}$. We adopted a Retrieval-Augmented Generation (RAG) framework~\cite{lewis2020retrieval} to feed only the most query-relevant information to the LLM.

Each node $\mathcal{V}\in \mathcal{G}$ is converted into a textual representation $d_i$, which is segmented into overlapping fragments with the text-splitting operator $\sigma$ with a fixed maximum length: 

\begin{equation}
    \mathcal{S} = \bigcup_i \sigma(d_i)
\end{equation}

An embedding function $E:\mathcal{S}\rightarrow\mathbb{R}^d$ (e.g., OpenAI's \texttt{text-embedding-3-large}) maps each fragment $s_i\in \mathcal{S}$ to a $d$-dimensional vector embeddings $v_i = E(s_i)$. The set of embeddings forms a searchable vector store $V = \{v_i\}$.  

The query provided by the user is also embedded as $q = E(\mathcal{Q})$ which is used to retrieve the top $k$ similar fragment $C$ from $V$:

\begin{equation}
    C = \text{Retrieve}_k(q, V).
\end{equation}

This retrieved context $C$ and the query $\mathcal{q}$ are then combined into a structured prompt to be fed into the LLM. The response from the LLM contains a predicted pose $p^*$ along with a label of the space and an explanation of the decision making. $p^*$ is then parsed to the motion execution module. 

\subsection{Motion Execution}

The target pose $p^*$ is passed to the ROS navigation stack via the \texttt{move\_base} action interface, outputting a goal message. With the goal received, the navigation stack perform collision-free trajectory planning using a global and local planner. Execution success is determined when the robot's current pose $p_c$ satisfies $||p_c - p_\text{final}||\leq \epsilon$ where $\epsilon$ denotes the convergence threshold. 
\section{EXPERIMENT}
\begin{figure}
    \centering
    \includegraphics[width=1.0\linewidth]{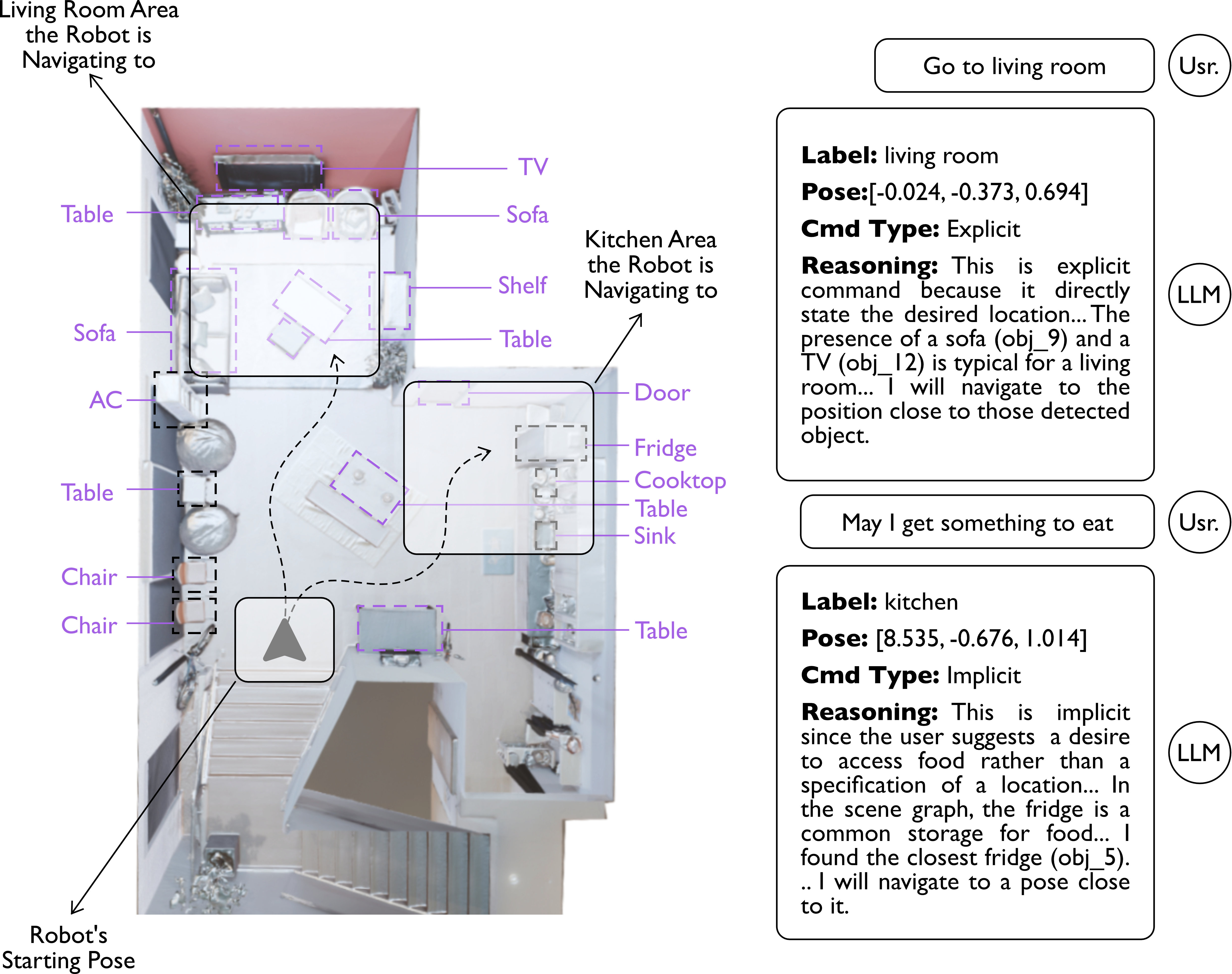}
    \caption{
    Explicit vs. implicit command example: explicit commands directly map the location to specific semantic objects while implicit commands require reasoning over contextual cues to infer the intended location. }
    \label{fig:explicit-implicit}
\end{figure}

\begin{table}[t]
    \centering
    \small
    \begin{tabular}{p{0.45\linewidth} p{0.45\linewidth}}
        \toprule
        \textbf{Explicit Commands} & \textbf{Implicit Commands} \\
        \midrule
        Go to the fridge in the kitchen & I'm hungry \\
        Navigate to the door table near the kitchen & I want to cook something \\
        Go to the kitchen sink & I need a drink \\
        Go to the dining table & I want to relax \\
        Navigate to the sofa near TV & Movie time \\
        Go to the TV & I'm tired \\
        Go to the bed & I need to study \\
        Navigate to the nightstand & I need to work quietly \\
        Go to the office & I need to wash my hands \\
        Navigate to the bedroom & 
        I need to use the bathroom \\
        Go to the toilet & Time for a shower \\
        Navigate to the shower & Go check my email \\
        Go to the washing machine & Let's eat \\
        Navigate to the trash in bedroom & I need to throw this away \\
        Go to the table in front of TV & Find a comfortable spot \\
        \bottomrule
    \end{tabular}
    \caption{Explicit and implicit command suites used for evaluation.}
    \label{tab:command_suites}
\end{table}

\begin{figure*}[t]
    \centering
    \includegraphics[width=0.3\textwidth]{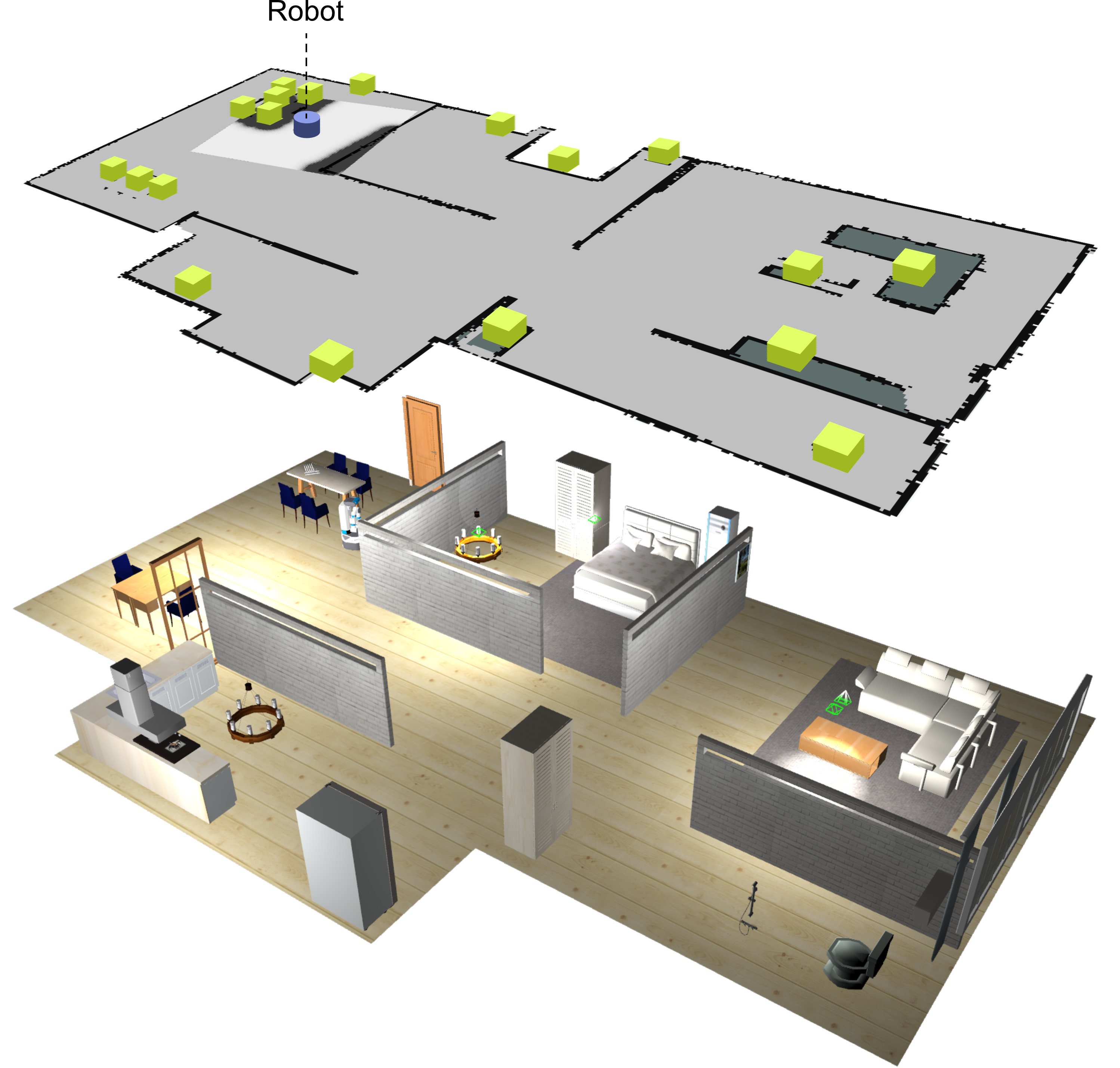}
    \includegraphics[width=0.3\textwidth]{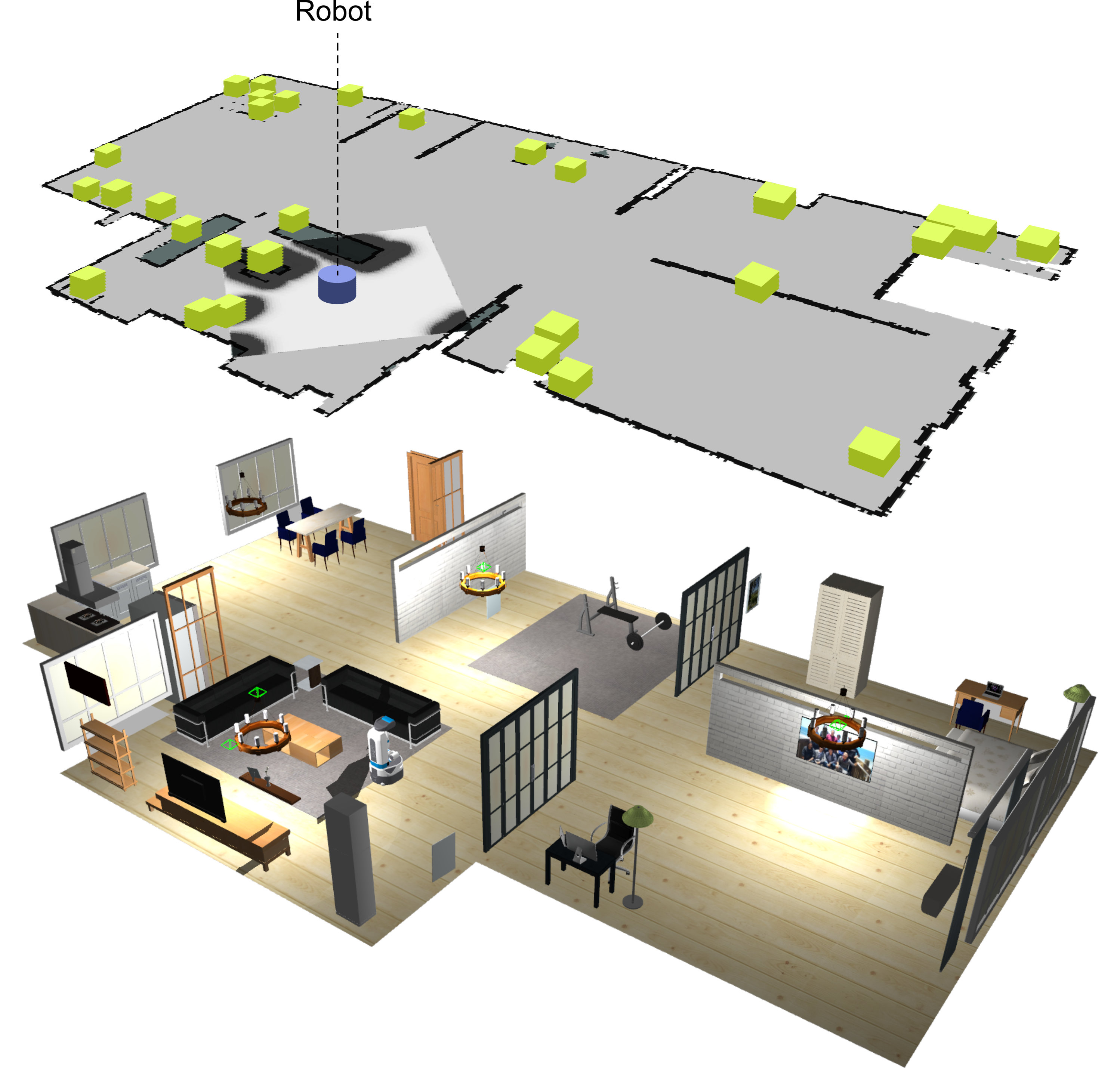}
    \includegraphics[width=0.3\textwidth]{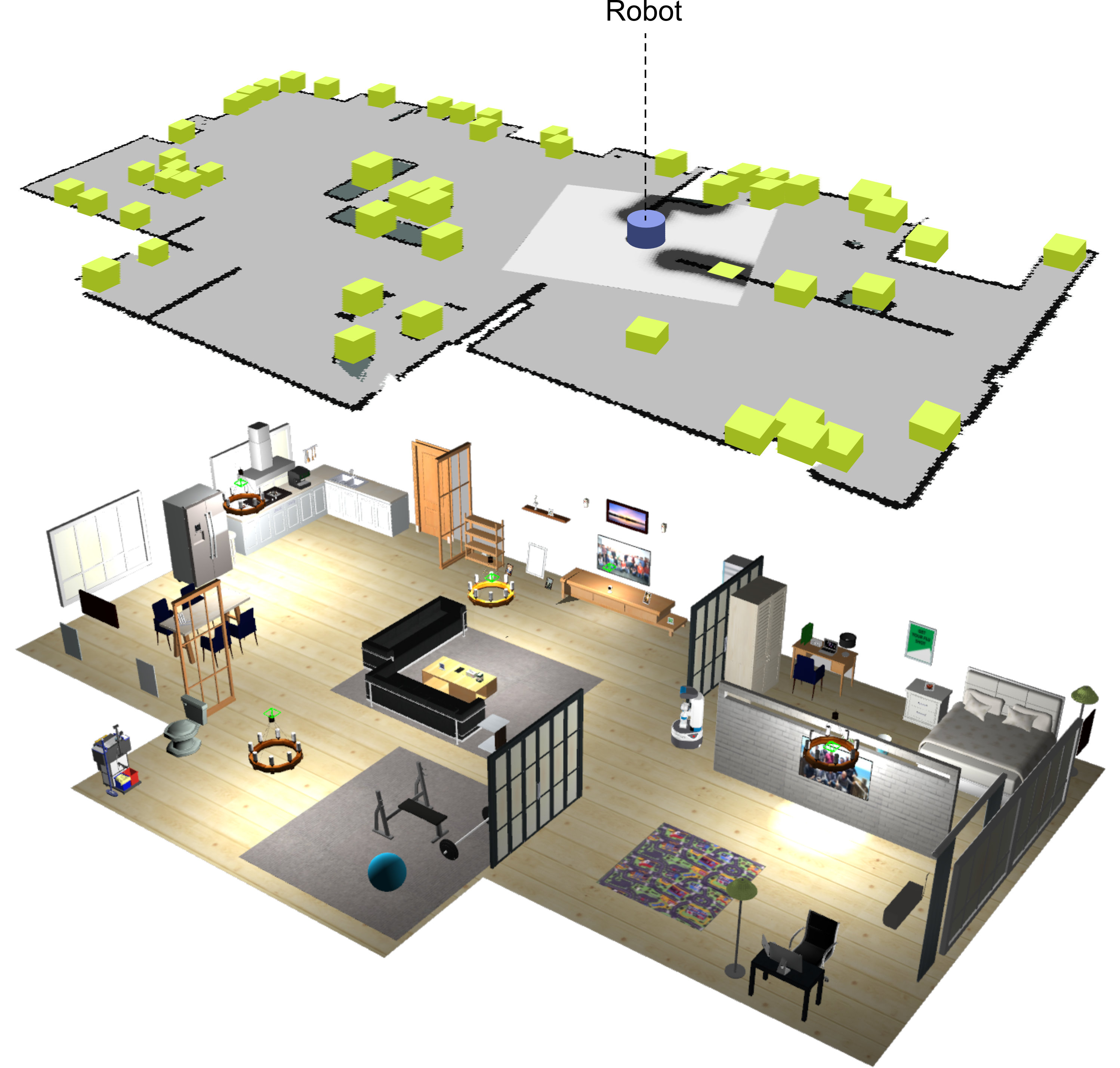}
    \caption{Top-down simulation environment with different complexities: low-complexity configuration on the left; medium-complexity configuration in the middle; high-complexity configuration on the right.}
    \label{fig:configs}
\end{figure*}

\subsection{Experimental Setup}
\label{subsec:experiment-setup}
Experiments were conducted in Gazebo with a Fetch mobile manipulator URDF. The main experimental base environment was an AWS Robomaker Small House World~\cite{aws_small_house_world}, integrated in ROS Noetic on a NVIDIA GeForce RTX 3070 GPU. Three environmental complexities were defined: low, medium, and high. A configuration refers to one specific version of the test world file. It uses the same base world but may differ in object counts, clutter, and number of semantic categories. Each category refers to an object class label used by the perception models such as ``chair'' and ``microwave''. Three complexity levels (low, medium, and high) were defined by object counts and clutter density. About 30 objects that are too small or poorly oriented for the foundation models to detect were excluded from the total number of objects in each configuration. Therefore, each low complexity configuration contains 10-20 detectable objects within 5-10 categories, medium configuration contains 25-45 detectable objects within 10-20 categories, and high configuration with 45-60 objects within 20+ categories (Fig.~\ref{fig:configs}). Each object belongs to one of the categories. We made 3 configurations per complexity level with 9 configurations in total for the experiment.  

\subsection{Explicit vs. Implicit Command Suites}
For downstream navigation tasks, we tested our system using both explicit (target-driven) and implicit (intent-driven) natural language commands (Fig~\ref{fig:explicit-implicit}). Explicit commands directly specify going or navigating to a named target, while implicit commands describe needs and or intents of the user, which requires the robot to infer the navigation target. We used 30 commands in total, including 15 explicit commands and 15 implicit commands (TABLE~\ref{tab:command_suites}). Each command was used to prompt the navigation task from a random starting pose and a desired ground truth terminal pose to which the robot should navigate. 

\subsection{Perception Comparison Metrics}
To quantify the difference across varied perception backbones, we performed an ablation study to examine how the CLIP-refinement modules with embeddings produced would affect the instance classification accuracy, contributing to the semantic map quality (represented by F1 score). We manually labeled the objects detected as true positive (TP) if the object is correctly detected, false positive (FP) if the object is detected but the category label was incorrect. Those objects that are not detected are labeled as false negative (FN). We evaluate detection quality using precision, recall, and F1 score on two backbones: baseline (GroundingDINO+SAM) and refined (GroundingDINO+SAM+CLIP), where $\text{Precision} = \text{TP}/(\text{TP}+\text{FP})$ and 
 $\text{Recall} = \text{TP}/(\text{TP}+\text{FN})$, giving:

 \begin{equation}
     \text{F1} = 2\cdot\frac{\text{Precision}\cdot\text{Recall}}{\text{Precision}+\text{Recall}}
\end{equation} 

\subsection{Retrieval Comparison Design}
For the reasoning comparison, we evaluate the impact of different levels of retrieval on the navigation performance while using the full navigation system. We varied the Retrieve$_k$ value from 1 to 9 to control the amount of knowledge available to the language model. We evaluate performance with varying $k\in\{1, 3, 5, 7, 9\}$, recording reasoning accuracy RA, the percentage of trials where the LLM identify the correct space label, and success rate, the percentage of trials where the robot reaches the correct location as the ground truth. 

\subsection{Overall Navigation Evaluation}
To assess the robot’s overall performance, we prompted it to navigate using both explicit and implicit commands, integrated with the defined perception backbones. In addition to evaluating the two perception backbones, which produced only a semantic map without object-wise relations, we also evaluated navigation with adjacency relations among objects added: 1) GroundingDINO + SAM + Relations, 2) GroundingDINO + SAM + CLIP + Relations. We recorded the robot’s success rate across different levels of complexity. Navigation is considered successful if the robot reaches a location that matches the ground truth space label and target pose. 
\section{RESULTS}
\begin{table*}[t]
    \centering
    \caption{Perception backbone ablation.}
    \begin{tabular}{l | c c c c c c c c}
    \toprule
    \textbf{Perception Backbone} & \textbf{Env. Complexity} & \textbf{Avg. Objs. Detected.} & \textbf{Avg.TP} & \textbf{Avg.FP} & \textbf{Avg.FN} & \textbf{Precision} & \textbf{Recall} & \textbf{F1} \\
    \hline
    GroundingDINO+SAM      & Low      & 27 & 21 & 4  & 2  & 0.840 & 0.913 & 0.875  \\
    GroundingDINO+SAM      & Med      & 33 & 20  & 8  & 5  & 0.714 & 0.800 & 0.755 \\
    GroundingDINO+SAM      & High     & 45 & 22 & 12 & 11 & 0.647 & 0.667 & 0.657  \\
    \hline
    GroundingDINO+SAM+CLIP & Low      & 23 & 14 & 7  & 2  & 0.667 & 0.875 & 0.757 \\
    GroundingDINO+SAM+CLIP & Med      & 32 & 18 & 7  & 7  & 0.642 & 0.720 & 0.720 \\
    GroundingDINO+SAM+CLIP & High     & 43 & 25 & 11 & 7  & 0.694 & 0.781 & 0.643 \\
    \bottomrule
    \end{tabular}
    \label{tab:perception_ablation}
\end{table*}

\begin{table*}[ht]
    \centering
    \caption{Reasoning backbone ablation with varying retrieval depth $k$ (fixed perception: GroundingDINO + SAM).}
    \begin{tabular}{l|cc|cc|cc}
    \toprule
    \multirow{2}{*}{k} & \multicolumn{2}{c|}{\textbf{Explicit}} & \multicolumn{2}{c|}{\textbf{Implicit}} & \multicolumn{2}{c}{\textbf{Combined}} \\
     & \textbf{RA} & \textbf{SR} & \textbf{RA} & \textbf{SR} & \textbf{RA} & \textbf{SR} \\
    \hline
    1 & 121/135 (0.896) & 110/135 (0.815) & 130/135 (0.963) & 129/135 (0.956) & 251/270 (0.930) & 239/270 (0.885) \\
    3 & 119/135 (0.881) & 110/135 (0.815) & 130/135 (0.963) & 129/135 (0.956) & 249/270 (0.922) & 239/270 (0.885) \\
    5 & 122/135 (0.904) & 112/135 (0.830) & 130/135 (0.963) & 129/135 (0.956) & 252/270 (0.933) & 241/270 (0.893) \\
    7 & 118/135 (0.874) & 111/135 (0.822) & 127/135 (0.941) & 127/135 (0.941) & 245/270 (0.907) & 238/270 (0.881) \\
    9 & 116/135 (0.859) & 109/135 (0.807) & 129/135 (0.956) & 129/135 (0.956) & 245/270 (0.907) & 238/270 (0.881) \\
    \bottomrule
    \end{tabular}
    \label{tab:retrieval_ablation}
\end{table*}

\begin{table*}[t]
    \centering
    \caption{Overall success rate across varied environmental complexity.}
    \begin{tabular}{l | c c c c c}
    \toprule
    \textbf{Backbone} & \textbf{Type} & \textbf{Low} & \textbf{Med} & \textbf{High} & \textbf{Overall} \\
    \hline
    GroundingDINO+SAM                & explicit & 44/45 (0.978) & 36/45 (0.800) & 35/45 (0.778) & 115/135 (0.852) \\
    GroundingDINO+SAM                & implicit & 45/45 (1.000) & 44/45 (0.978) & 42/45 (0.933) & 131/135 (0.970) \\
    \hline
    GroundingDINO+SAM+CLIP           & explicit & 43/45 (0.956) & 35/45 (0.778) & 34/45 (0.756) & 112/135 (0.830) \\
    GroundingDINO+SAM+CLIP           & implicit & 45/45 (1.000) & 41/45 (0.911) & 38/45 (0.844) & 124/135 (0.919) \\
    \hline
    GroundingDINO+SAM+Relations      & explicit & 44/45 (0.978) & 39/45 (0.867) & 39/45 (0.867) & 122/135 (0.904) \\
    GroundingDINO+SAM+Relations      & implicit & 44/45 (0.978) & 41/45 (0.911) & 42/45 (0.933) & 127/135 (0.941) \\
    \hline
    GroundingDINO+SAM+CLIP+Relations & explicit & 44/45 (0.978) & 36/45 (0.800) & 34/45 (0.756) & 114/135 (0.844) \\
    GroundingDINO+SAM+CLIP+Relations & implicit & 45/45 (1.000) & 39/45 (0.867) & 38/45 (0.844) & 122/135 (0.904) \\
    \bottomrule
    \end{tabular}
    \label{tab:overall_results}
\end{table*}

\begin{table}[t]
    \centering
    \caption{Effect of relational attributes added on reasoning accuracy with varying retrieval depth $k$.}
    \begin{tabular}{l|c c c c}
    \toprule
    \textbf{k} & \textbf{Type} & \textbf{Without Relations} & \textbf{With Relations} & \textbf{$\Delta$} \\
    \hline
    \multirow{2}{*}{1} & explicit & 115/135 (0.852) & 121/135 (0.896) & +0.044 \\
                       & implicit & 130/135 (0.963) & 130/135 (0.963) & 0.000 \\
    \hline
    \multirow{2}{*}{3} & explicit & 115/135 (0.852) & 119/135 (0.881) & +0.030 \\
                       & implicit & 130/135 (0.963) & 130/135 (0.963) & 0.000 \\
    \hline
    \multirow{2}{*}{5} & explicit & 116/135 (0.859) & 122/135 (0.904) & +0.044 \\
                       & implicit & 130/135 (0.963) & 130/135 (0.963) & 0.000 \\
    \hline
    \multirow{2}{*}{7} & explicit & 115/135 (0.852) & 118/135 (0.874) & +0.022 \\
                       & implicit & 130/135 (0.963) & 127/135 (0.941) & -0.022 \\
    \hline
    \multirow{2}{*}{9} & explicit & 114/135 (0.844) & 116/135 (0.859) & +0.015 \\
                       & implicit & 129/135 (0.956) & 129/135 (0.956) & 0.000 \\
    \bottomrule
    \end{tabular}
    \label{tab:relations_effect}
\end{table}

\subsection{Perception Backbone Ablation}
\label{subsec:perception-rst}
Perception performance degrades with increasing environmental complexities with both false positive (FP) and false negative (FN) rising (TABLE~\ref{tab:perception_ablation}). While the CLIP-refined backbone achieved higher recall than the baseline in some conditions, this came with a cost of lower precision and F1. The lower F1 indicates a lower semantic map quality, which directly impacted the downstream reasoning accuracy since the LLM depends on correct object labels and poses to infer the navigation targets. 

\subsection{Retrieval Analysis}
\label{subsec:retrieval-rst}
Across different retrieval depth, there was limited change in success rate (TABLE~\ref{tab:retrieval_ablation}). SR varied by less than $2\%$ for both explicit commands (from about 0.81 to 0.83) and implicit commands (from about 0.93 to 0.97). This result indicates that the downstream navigation task performance has a greater influence from the semantic map representation rather than the retrieval depth. The LLM performed consistently across retrieval depth with ($SR_\text{explicit}>0.8$ and $SR_\text{implicit} > 0.9$). The optimal retrieval depth for explicit commands was $k=5$, achieving $SR = 0.83$ and $RA = 0.91$, even though this is not remarkable compared to trials of other $k$ values. Performance for implicit commands was even more stable between about 0.93 to 0.97 across all $k$ tested. 

\subsection{Overall Navigation Performance}
\label{subsec:overall-rst}
Environmental complexities affect performance using explicit commands more than that using the implicit ones, declining from around 0.97 to 0.76 for explicit commands versus only about 10\% (from 1.0 to about 0.90) for implicit commands (TABLE~\ref{tab:overall_results}). With different systems' configuration, navigation performance degrades as the environmental complexity increases from SR-Low to SR-High. The observed degradation in navigation performance indicates that the increasing perceptual and reasoning challenges were introduced by the cluttering, occlusions, and greater instance density. The GroundingDINO+SAM system demonstrated the most consistent performance across complexity levels for implicit commands, maintaining an above 0.90 SR even in the high complexity environment. Even though the performance of the same system dropped from about 0.97 to 0.77 as the complexities increase, adding the relation attributes improve the performance, especially the performance using explicit commands in medium and high complexity settings (TABLE~\ref{tab:relations_effect}).
\section{Discussion}
The following discussion examines the interplay between perception accuracy, scene graph fidelity, retrieval depth, and commands types in shaping navigation performance,  We analyzed how each design choice contributes or limits the system ability to interpret natural language commands, examining implication for designing language-driven indoor navigation systems.

Even though the CLIP embedding added the raw visual feature of the object detected, it did not necessarily improve the quality of the semantic map. While the CLIP-based object classification can be more accurate than GroundingDINO-based method on static images, such advantage does not consistently transfer to mobile robotic settings. The embeddings captured after the GroundingDINO detection may suffer from suboptimal viewpoints, occlusions, or poor orientation. The CLIP-refinement modules may occasionally replace the correct categories with the incorrect categories, reducing F1 score of the detection. 
Navigation performance was primarily affected by perception accuracy and scene graph fidelity rather than retrieval depth. Increasing clusters and occlusions of objects degraded the semantic map quality that is used by the downstream reasoning. This performance dependency suggests that to enhance the system performance, one should prioritize enhancing perception robustness and richer relational attributes rather than relying on context retrieval mechanisms. In our system, each retrieved item was not just the raw text snippet or a single object label but already represented a structured scene graph node containing rich semantic information, which provided sufficient context for the system to reason over to determine the navigation goal. Because of this compact well-structured retrieval, we found that the top-1 result was already relevant for the user command.

The performance difference between using explicit and implicit commands indicates a essential trade-off for system design. This difference is caused by implicit commands corresponding to multiple valid ground-truth interpretations, whereas explicit commands involved relational descriptions and only had a single ground truth. For example, commands such as "I am hungry" had multiple valid ground truth targets including the kitchen table, refrigerator, or dining area, which all satisfy this hunger-related query. Such flexibility in acceptable reasoning outcomes may yield a greater success rate when considering the appropriateness of the selection. However, while implicit commands can have multiple appropriate navigation outcomes from a simulation evaluation perspective, users typically have a specific location in mind when providing implicit commands. In these cases, had the system been forced to commit to a single target location, the performance of using the implicit commands may be worse than using the explicit commands due to ambiguity in intent-to-location mapping. By contrast, the explicit commands such as ``go to the table in front of TV'' have a single, rigid ground truth target, which makes the reasoning more stringent than the implicit cases. The ambiguity presented in the implicit commands highlights a critical challenge: implicit commands may require a clarification mechanism such as a multi-turn dialogue~\cite{han2025dialnav, lin2025ask} that guides the robot to interactively resolve ambiguity to confirm users' intended target location before the navigation. 

Relational attributes benefited the explicit command-based performance, indicating the importance of spatial relationships for applications which requires object-specific navigation. In particular, these relationships supported improved success rates of explicit commands that involved relational description such as ``go to the table in front of the TV,'' and ``find a chair in the kitchen.'' These result demonstrates that the relational representation strengthens the object-grounded navigation. This performance gain due to incorporating the adjacency relations attributes to the structured nature of the explicit commands. These explicit commands involving relational description such as ``table in front of the TV,'' and ``chair in the kitchen'' are inherently graph-structured queries. With those relations entities added, the system shifts the problem from pure semantic grounding to structured graph reasoning tasks, which enables precise constraints satisfaction and target reasoning.

This work has three main limitations that indicates potential future works. 
First, navigation failure lacks an automated error attribution across different pipeline stages. It is unknown whether the error of a trial originated from incorrect detection and classification from perception stage, missing object relations from scene graph construction, or LLM's misinterpretation from reasoning stage. Future work should focus on incorporating automatic error tracing and failure analysis mechanism, attributing errors to specific pipeline components. 
Second, all experiments were conducted in simulation with controlled conditions, which leaves real-world generalization untested. Future work should validate the pipeline on physical robots in real-world scenarios that contain dynamic obstacles, human presence, sensor noise, and visual appearances that may not be well represented in foundation models' training data. 
Third, the pipeline does not support object manipulation, which represents a critical direction for home assistive robots. Expanding our current framework to incorporate manipulation planning and interaction such as opening doors and rearranging items based on users' commands represents a critical future direction for achieving useful home assistive robots.
\section{CONCLUSION}
We presented a two-stage semantic mapping pipeline by integrating foundation model perception with LLM-driven reasoning over structured scene graphs, supporting both explicit and implicit command reasoning for indoor navigation. This formulation demonstrated higher success rates using the implicit commands that contains linguistic ambiguity than the explicit ones as the implicit commands could include multiple appropriate target locations. Simulation experiments demonstrated that the navigation performance was primarily affected by perception fidelity and scene graph quality rather than retrieval depth. These findings suggests that for intent-driven navigation, one should design systems that support users' intended goal with the presence of language ambiguity, which would be more practical than single-target grounding. Future work should extend this approach to real-world environments, multi-robot settings, and object manipulation tasks to allow richer human-robot interaction in various operation domain.

\addtolength{\textheight}{-1cm}   




\bibliographystyle{plain}
\bibliography{references}

\end{document}